# Microcontroller-Based Automatic Winding System for Improved Accuracy and Productivity in Coil Manufacturing

Khondokr Olin Mostafa
*Dept. of Electrical and Electronic Engineering*
*University of Rajshahi*
Rajshahi-6205, Bangladesh
s2011079103@ru.ac.bd

M. Mamun-Ur-Rashid Khandker
*Dept. of Electrical and Electronic Engineering*
*University of Rajshahi*
Rajshahi-6205, Bangladesh
khandker@ru.ac.bd

***Abstract*—Manual coil winding for small transformers, motors and inductors suffers from inaccurate turn counts, non-uniform wire pitch and low throughput, while commercial CNC winders are too expensive for small-scale production and teaching laboratories. This paper presents the design, implementation and evaluation of a low-cost two-axis Automatic Winding Machine (AWM) built around an Arduino Mega 2560 and a CNC Shield with A4988 drivers. Two NEMA 17 stepper motors drive the bobbin rotation (Y-axis) and the wire-guide traverse (X-axis). The operator enters the number of turns, the turns per centimetre and the coil length on a 4×4 matrix keypad, with prompts and status shown on an I2C 1602 LCD. A Bresenham-type integer accumulator distributes the traverse steps proportionally over the spindle steps and reverses the traverse at the end of each layer, so that the wire is laid at a constant pitch. Functional and winding trials on cylindrical formers showed that the final turn count consistently matched the programmed value and that the wire lay was uniform with minimal visible gaps or overlaps. Step loss was observed when the spindle pulse interval was reduced below 500 µs. The complete hardware costs approximately 9,790 BDT, which makes the machine suitable for educational use and small-batch coil production.**

***Index Terms*—Automatic coil winding, Arduino Mega, Bresenham algorithm, CNC shield, stepper motor, synchronized motion control, transformer winding.**

## I. INTRODUCTION

Coil winding is fundamental to electrical engineering, forming the core of electromagnetic devices such as electric motors, power transformers, inductors and relays. The quality of the winding directly influences a device’s efficiency, impedance, temperature behaviour and lifespan [1]. Historically, coil production has relied on two extremes: high-precision, large-scale CNC industrial machines, or manual winding.

For small-scale manufacturing, prototyping and educational laboratories, manual winding has been the default. Manual processes are, however, prone to errors in turn count, inconsistent wire pitch and non-uniform tension, all of which affect coil performance [2], [3]. Commercial automated solutions, particularly those capable of multi-degree-of-freedom windings or active tension control, require a prohibitive capital investment [1], [4].

The conventional manual process presents four specific problems. First, it is time-consuming and makes it difficult to obtain an accurate count of primary and secondary turns, which is a main cause of rejected coils [3]. Second, uniform spacing between adjacent turns is hard to maintain by hand, which leads to poor copper fill factor, increased bulk and local hotspots that degrade insulation [5]. Third, even a simple two-axis winder requires real-time synchronization between core rotation and wire-guide traverse to lay the wire uniformly [4]. Fourth, wire tension becomes increasingly critical as winding speed rises [1].

This work addresses the first three problems with a low-cost Automatic Winding Machine (AWM) based on the Arduino platform and stepper motors, aimed at educational training and small-batch production of transformer and motor coils [2], [5]. The main contributions are:

1) a two-axis winding machine (spindle rotation and wire-guide traverse) using an Arduino Mega 2560, a CNC Shield and two NEMA 17 stepper motors;
2) a keypad-and-LCD operator interface for entering the total turns, the turns per centimetre (TPC) and the coil length;
3) a Bresenham-type integer accumulator that synchronizes the traverse with the spindle and reverses the traverse at each layer boundary; and
4) experimental validation of turn-count accuracy and wire-lay uniformity, together with a cost analysis and an error-source study.

Active wire-tension control is outside the scope of this work; tension is provided by a basic passive device. The design is limited to cylindrical and rectangular bobbins, excluding complex geometries such as meander or in-slot stator windings [4].

The rest of the paper is organized as follows. Section II reviews related work. Section III describes the system architecture and hardware. Section IV presents the synchronized winding algorithm and software. Section V describes the implementation and calibration, Section VI reports the tests and results, Section VII discusses advantages, limitations and cost, and Section VIII concludes the paper.

# II. Related Work

## A. Classes of Winding Machines

Winding machines range from manually operated lathes to multi-axis CNC systems. *Manual and semi-automatic machines* rotate the core with a geared spindle while the operator guides the wire; they are inexpensive but depend heavily on operator skill [2], [3]. *Industrial CNC winders* use many actuators and degrees of freedom to produce complex patterns such as the meander-structured air-gap windings of lightweight electric machines, for which a 13-degree-of-freedom machine has been reported [4]. Such machines often include advanced control for high-speed operation, for example iterative learning sliding mode control for active wire tension [1]. *Microcontroller-based automatic machines*, the category of the present work, use inexpensive microcontrollers and stepper motors to automate the spindle and the traverse guide, targeting precision, repeatability and digital turn counting for simple coil geometries [2], [5].

## B. Previous Work

Vaskar *et al.* [2] designed an inexpensive coil winding machine driven by two stepper motors on the Arduino platform for student training. Mulik and Kamble [5] developed an automatic transformer winding machine to improve manufacturing productivity. Sadiq *et al.* [3] implemented an automatic winder for small 230 V/12 V AC transformers with a digital counter covering 0–5000 turns for both primary and secondary coils. Patel and Sharma [6] used a motion-control strategy based on Bresenham’s line algorithm [7] to generate traverse steps proportionally and synchronously with the spindle steps; this approach is adopted here. Lu *et al.* [1] showed that passive tension devices are inadequate at high winding speeds, which motivates excluding active tension control from a low-cost machine and concentrating on synchronization. Table I summarizes the differences between manual and microcontroller-based automatic winding.

TABLE I
Comparison of Manual and Automatic Winding

| Feature | Manual winding | Automatic (microcontroller-based) |
| --- | --- | --- |
| Turn-count accuracy | Low; relies on manual or mechanical counting [3] | High; digital counting in firmware over the programmed range (e.g., 0–5000 turns) [3] |
| Wire distribution (pitch) | Inconsistent; depends on operator skill, poor copper fill [5] | Uniform; synchronized spindle and traverse motion [6] |
| Production speed | Slow; labour cost and fatigue errors [2] | Faster; minimizes human error [2] |
| System cost | Very low | Low to moderate; Arduino and stepper motors [2] |

While industrial machines focus on complex kinematics and active tension control [1], [4], the present work offers a cost-effective, easily replicated two-axis machine that provides accurate turn counts and uniform pitch for cylindrical and rectangular coils.

# III. System Design

## A. Architecture

Fig. 1 shows the block diagram of the AWM. The Arduino Mega 2560 is the central controller. It reads commands from the 4×4 matrix keypad and shows prompts and status on the 1602 LCD through an I2C module. The computed step pulses are sent to the CNC Shield, whose A4988 drivers convert the logic signals into motor currents for the two NEMA 17 stepper motors. The machine uses a two-axis architecture common in basic CNC applications:

- **X-axis (wire-guide traverse):** linear motion of the wire guide along the bobbin, which sets the wire pitch and the traverse length.
- **Y-axis (spindle rotation):** rotation of the bobbin or coil former, which sets the number of turns and the winding speed.

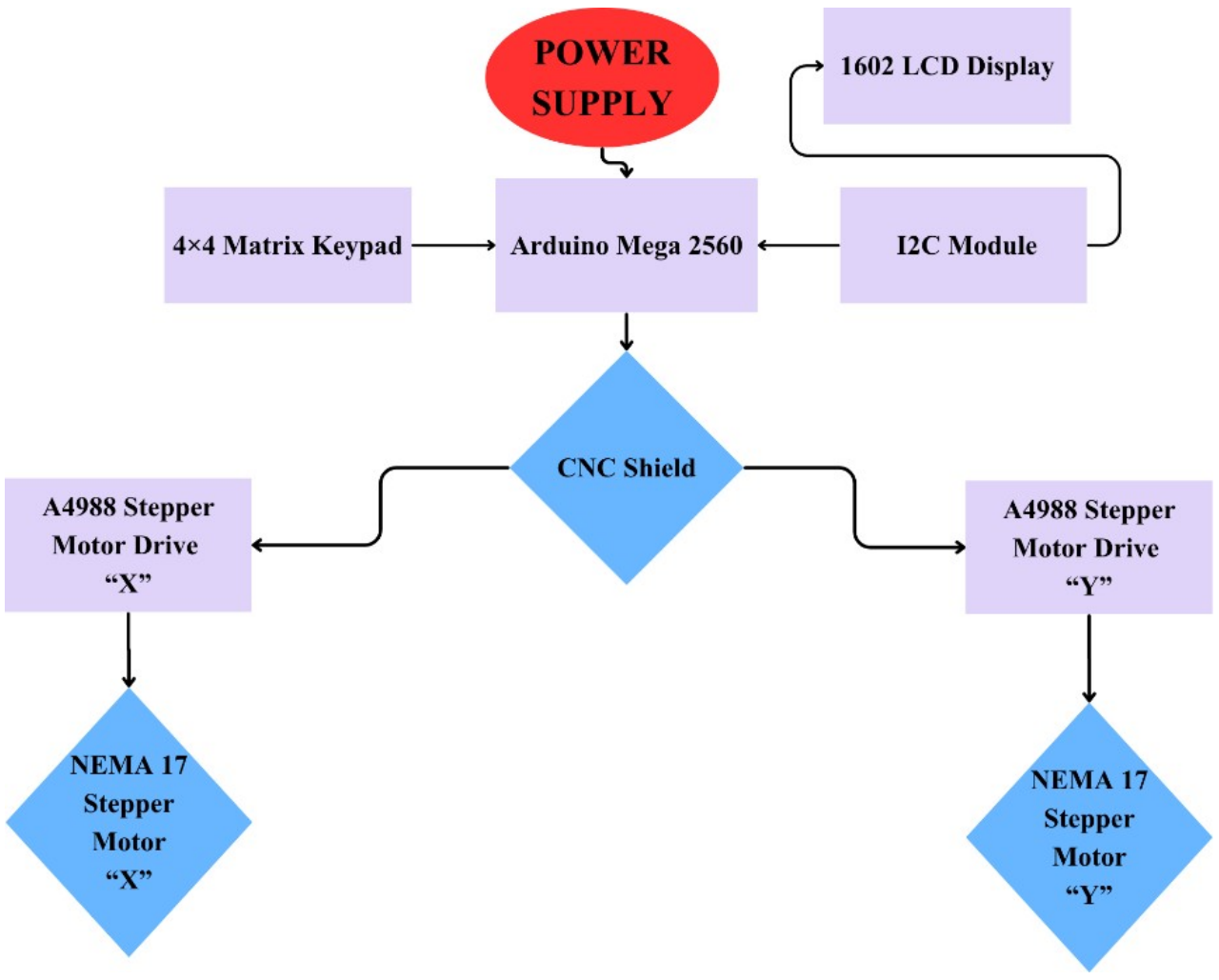

Fig. 1. Block diagram of the automatic winding machine.

## B. Hardware Components

The components were selected to balance cost against the precision required for small-scale and educational use [2], [5], and are listed in Table II. The Arduino Mega 2560 [8] was chosen over the Uno for its larger number of digital I/O pins, needed to drive the CNC Shield, scan the keypad and drive the LCD at the same time, and for its larger memory. The CNC Shield [9] provides driver sockets for the X, Y, Z and A axes and jumper-selectable microstepping. NEMA 17 stepper motors [10] provide repeatable discrete angular steps, which suits open-loop turn counting and positioning without encoders. The I2C 1602 LCD [11] needs only two signal lines, and the 4×4 keypad reads 16 keys with 8 pins.

TABLE II
Hardware Components

| Component | Role in the system |
| --- | --- |
| Arduino Mega 2560 | Central controller: input handling, step computation, pulse generation |
| CNC Shield + A4988 drivers | Step/direction interface and motor current for X and Y axes |

| Component | Role in the system |
| --- | --- |
| 2 × NEMA 17 stepper | Y: spindle rotation; X: lead-screw traverse (4.0 mm/rev) |
| 1602 LCD with I2C module | Prompts, entered values and job status |
| 4×4 matrix keypad | Numeric entry; ‘*’ clears, ‘#’ confirms |
| Power supply | 5 V logic; 12 V for motor drivers |

Fig. 2 shows the wiring of the controller, drivers, motors, keypad and display. The system uses two supply levels: 5 V DC for the Arduino, LCD and keypad logic, supplied through USB or a regulator, and 12 V DC at higher current for the stepper motors, connected directly to the driver inputs on the CNC Shield so that motor current does not introduce noise or voltage drops in the logic supply.

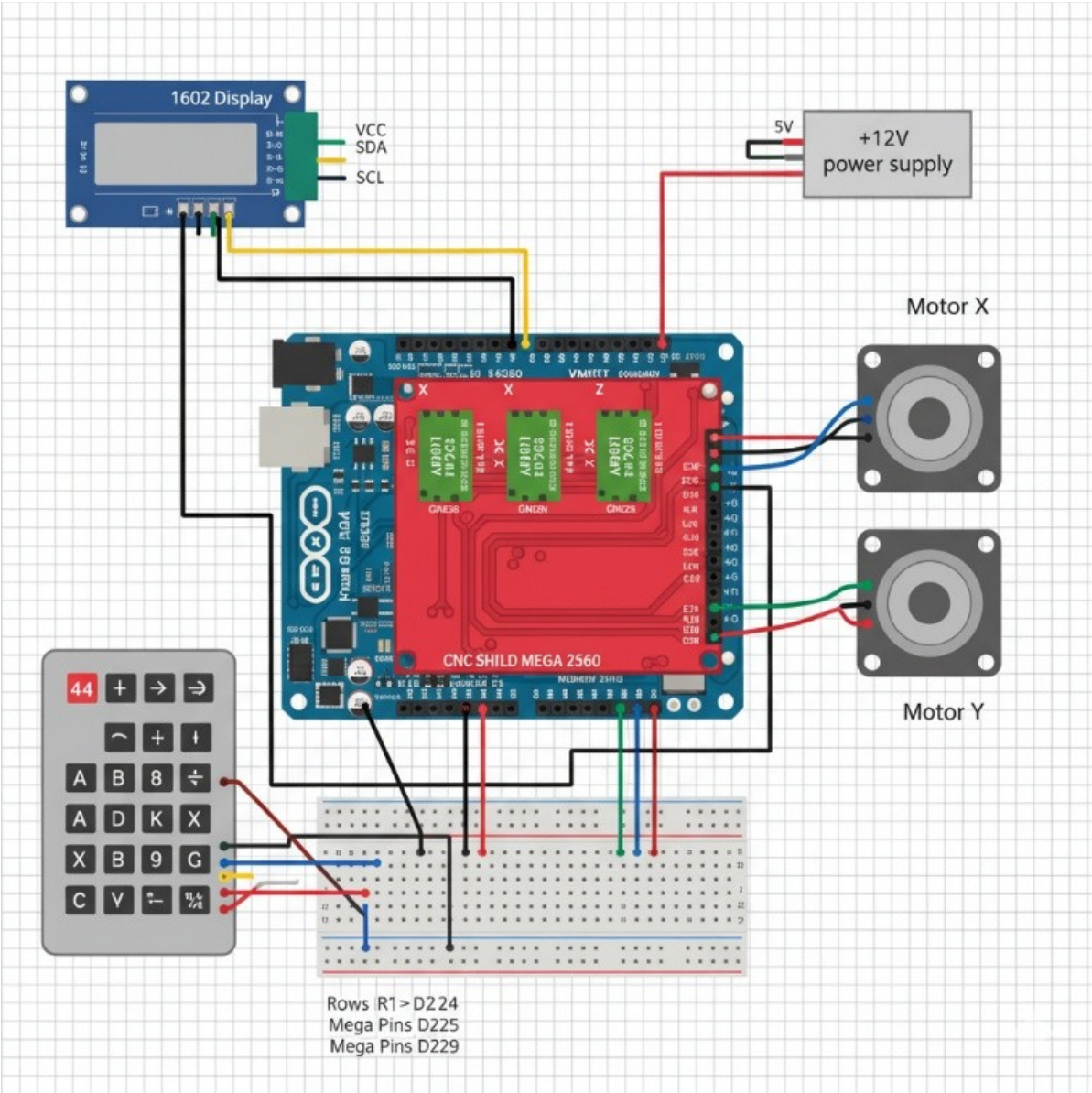

Fig. 2. Hardware connection diagram of the controller, CNC Shield, stepper motors, keypad and LCD.

## IV. Synchronized Winding Algorithm

### *A. Winding Parameters*

The working principle of the AWM is proportional, synchronized motion of the X and Y axes: the wire guide must advance by one pitch for every revolution of the former. The operator enters three integers: the total number of turns $N$, the turns per centimetre $n$ (TPC), which accounts for the wire gauge, and the coil length $L$ in centimetres. With $s = 200$ full steps per motor revolution and a lead-screw travel of $p = 4.0$ mm per revolution, the firmware computes the total spindle steps, the turns per layer, the spindle steps per layer and the traverse steps per layer:

$$S_{\mathrm{Y}} = N \cdot s \tag{1}$$

$$N_{\mathrm{L}} = n \cdot L \tag{2}$$

$$S_{\mathrm{YL}} = N_{\mathrm{L}} \cdot s \tag{3}$$

$$S_{\mathrm{XL}} = \mathrm{round}[(s / p) \cdot 10L] \tag{4}$$

where $L$ is converted to millimetres in (4), so that the traverse resolution is $s/p = 50$ steps/mm at full step. The resulting wire pitch is $1/n$ cm per turn.

### *B. Bresenham-Type Step Distribution*

Bresenham’s line algorithm [7] decides, at each iteration along the major axis, whether to step the minor axis, so that the generated line keeps the required slope using only integer arithmetic. In the AWM the spindle is the major axis and the traverse the minor axis, and the required slope is $S_{\mathrm{XL}}/S_{\mathrm{YL}}$. In the classic form, a decision parameter $E = 2S_{\mathrm{X}} - S_{\mathrm{Y}}$ is initialized; at every spindle step the traverse is stepped when $E > 0$ (and $E$ is reduced by $2S_{\mathrm{Y}}$), and $E$ is increased by $2S_{\mathrm{X}}$ [6]. The firmware implements the equivalent accumulator form given in Algorithm 1: an accumulator is increased by $S_{\mathrm{XL}}$ at every spindle step, and when it reaches $S_{\mathrm{YL}}$ the traverse is stepped and $S_{\mathrm{YL}}$ is subtracted. Exactly $S_{\mathrm{XL}}$ traverse steps are therefore produced over every $S_{\mathrm{YL}}$ spindle steps, spread as evenly as integer steps allow. When the traverse has made $S_{\mathrm{XL}}$ steps, one layer is complete and the traverse direction is reversed after a 50 ms settling delay.

**Algorithm 1:** Synchronized winding with layer reversal

```
acc ← 0; y ← 0; x ← 0; dir ← forward
while y < S_Y do
    pulse Y step (500 µs high, 500 µs low); y ← y + 1
    acc ← acc + S_XL
    if acc ≥ S_YL then
        pulse X step (600 µs high, 600 µs low)
        acc ← acc − S_YL; x ← x + 1
        if x = S_XL then x ← 0; reverse dir; wait 50 ms
display “Done Winding!” and return to input mode
```

### *C. Software Flow*

The firmware, written in C++ for the Arduino Mega using the Keypad and LiquidCrystal_I2C libraries, runs in two modes (Fig. 3). In *input mode*, the LCD prompts in turn for “Y turns”, “X TPC” and “X Length cm”; digits are entered on the keypad, ‘*’ clears the entry and ‘#’ confirms it. Zero or negative values are rejected with an “Invalid input” message and the entry restarts. After the third value, (1)–(4) are evaluated, the counters and the accumulator are reset, and the machine enters *running mode*, in which Algorithm 1 is executed. On completion the LCD shows “Done Winding!” and the machine returns to input mode for the next job.

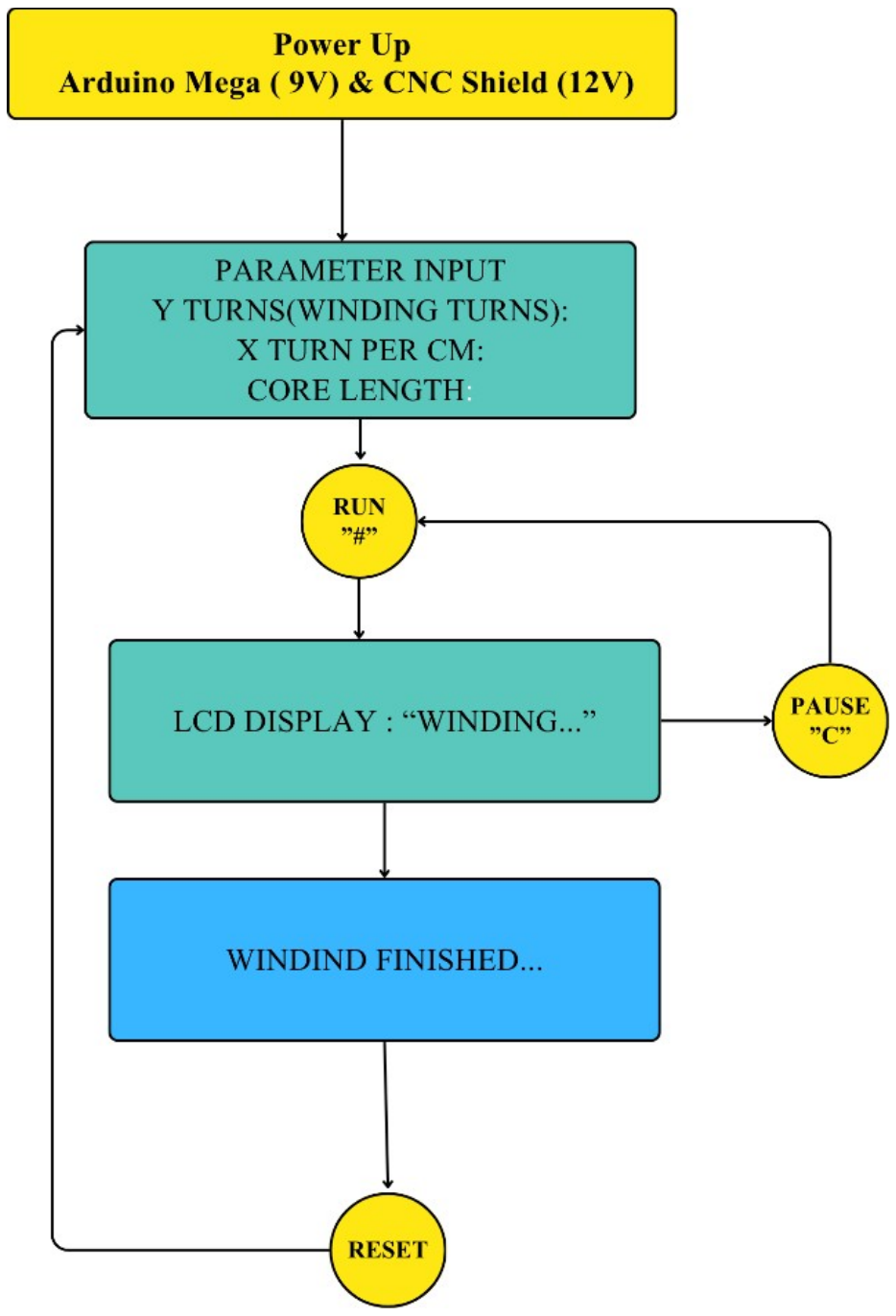

Fig. 3. Flowchart of the coil winding machine operation.

### *D. Worked Example and Design Bounds*

For the job shown in Fig. 6 ($N$ = 500 turns, $n$ = 5 TPC, $L$ = 5 cm), (1)–(4) give $S_Y$ = 100 000, $N_L$ = 25 turns per layer, $S_{YL}$ = 5000 and $S_{XL}$ = 2500, i.e., one traverse step for every two spindle steps, a pitch of 2 mm and 20 traverse passes. The following bounds follow directly from the firmware parameters and were not measured separately. Because Algorithm 1 issues at most one traverse step per spindle step, the ratio $S_{XL}/S_{YL} = 2.5/n$ must not exceed 1, which requires $n \geq 2.5$ TPC (pitch ≤ 4 mm, the lead-screw travel per revolution). With a 1 ms spindle step period (2 × 500 µs), the spindle speed cannot exceed 300 r/min, and the 1.2 ms traverse pulses lower it further; for the example job the step period is about 1.6 ms, about 190 r/min. Since all inputs are integers, the pitch can only take values of $1/n$ cm.

## V. IMPLEMENTATION AND CALIBRATION

### *A. Hardware Assembly*

The two-axis mechanism was built on a rigid frame able to withstand the dynamic forces of winding (Fig. 4). One NEMA 17 motor drives the spindle (bobbin holder); this axis carries the inertia of the core and requires stable torque. The second motor drives a lead screw with 4.0 mm travel per revolution to form the wire-guide traverse, mounted parallel to the spindle and aligned for smooth movement along the full winding length. The LCD and keypad are placed on a control panel convenient for the operator.

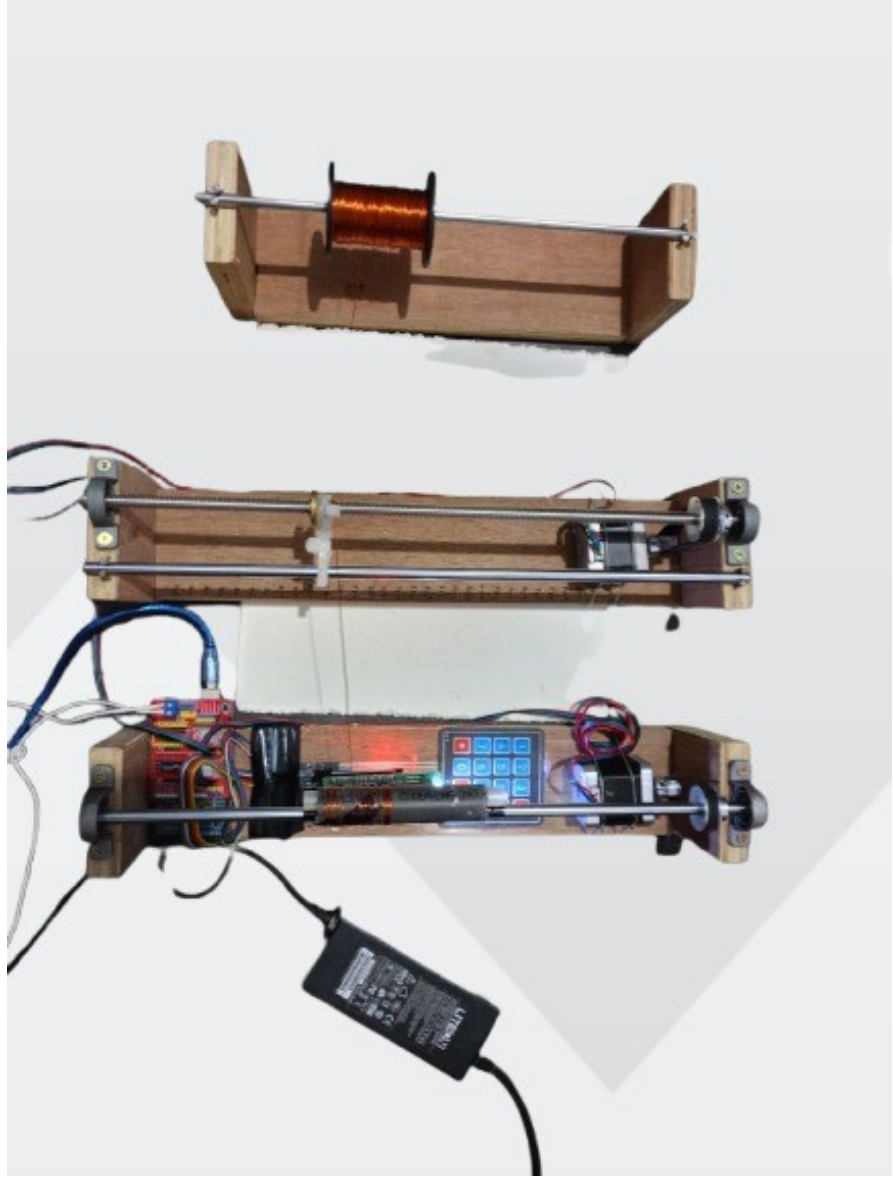

Fig. 4. Experimental setup of the automatic winding machine.

### *B. Electrical Connections*

The Arduino Mega is seated under the CNC Shield, which routes the step and direction signals to the X and Y driver sockets (step/direction pins 2/5 for X and 3/6 for Y). A4988 drivers are installed on the shield and their current-limit potentiometers are adjusted to the NEMA 17 rating. Although the microstepping jumpers can be set (e.g., to 1/16 step) for smoother motion, the firmware assumes full steps for simplicity and speed. The LCD uses the I2C bus (SDA/SCL) at address 0x27, and the keypad rows and columns are connected to digital pins 22–36 (Fig. 5).

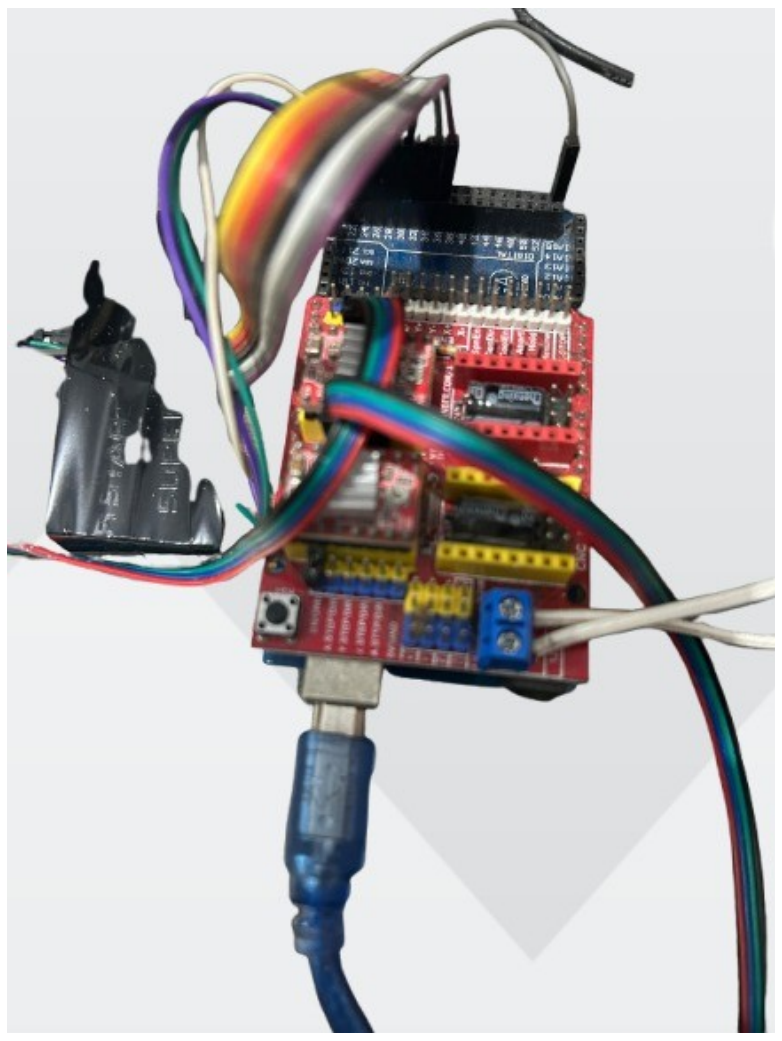

Fig. 5. Arduino Mega with CNC Shield used to control the AWM.

### *C. Calibration*

*Traverse steps per millimetre.* This is the most important constant. The theoretical value is 200 steps/4.0 mm = 50 steps/mm at full step. It was checked by commanding a fixed traverse distance (e.g., 10 cm) and measuring the actual travel with a digital caliper; any deviation is corrected through the lead-screw travel constant in the firmware.

*Spindle steps per turn.* The spindle was commanded to make 200 steps, and a full 360° revolution was verified visually to confirm the driver configuration and pin assignment.

*Speed tuning.* The spindle and traverse pulse timings were adjusted iteratively to find the fastest setting at which the motors do not skip steps under load.

## VI. Testing and Results

### *A. Test Procedure*

The machine was tested in five stages, from individual components to full winding jobs:

1) *Component test:* keypad input, LCD output and motor direction pins.
2) *Unit motion test:* X and Y motors driven independently to verify motion, speed and direction control.
3) *No-load functional test:* a job run without wire or core to verify that the expected total number of spindle steps and traverse reversals were executed.
4) *Winding trials:* Test A, low TPC (thick wire) on a short core; Test B, high TPC (thin wire) on the maximum core length; Test C, a balanced coil following recommended specifications for a small transformer.
5) *Stop and emergency test:* the system halts when the programmed spindle steps are completed, and a simulated emergency stop (power interruption) causes no mechanical damage such as wire breakage.

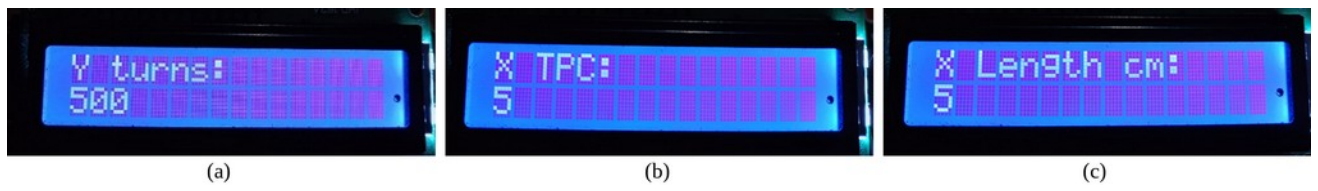

Fig. 6. LCD prompts during job entry: (a) total spindle turns (Y turns = 500), (b) turns per centimetre (X TPC = 5), (c) bobbin length (X Length cm = 5).

### *B. Results and Observations*

*Turn-count accuracy.* In all tests the final spindle turn count consistently matched the programmed value. Because the open-loop stepper drive ties every turn to a fixed number of pulses, the count is determined by the firmware rather than by the operator, removing the counting errors and time cost of manual winding.

*Wire-lay uniformity.* In all winding trials the wire lay was uniform across the core length with minimal visible gaps or overlaps (Fig. 7), confirming that the traverse steps were distributed in proportion to the spindle steps and that the programmed TPC was achieved mechanically. Uniform lay is important because inconsistent lay reduces the copper fill factor and causes local heating [5].

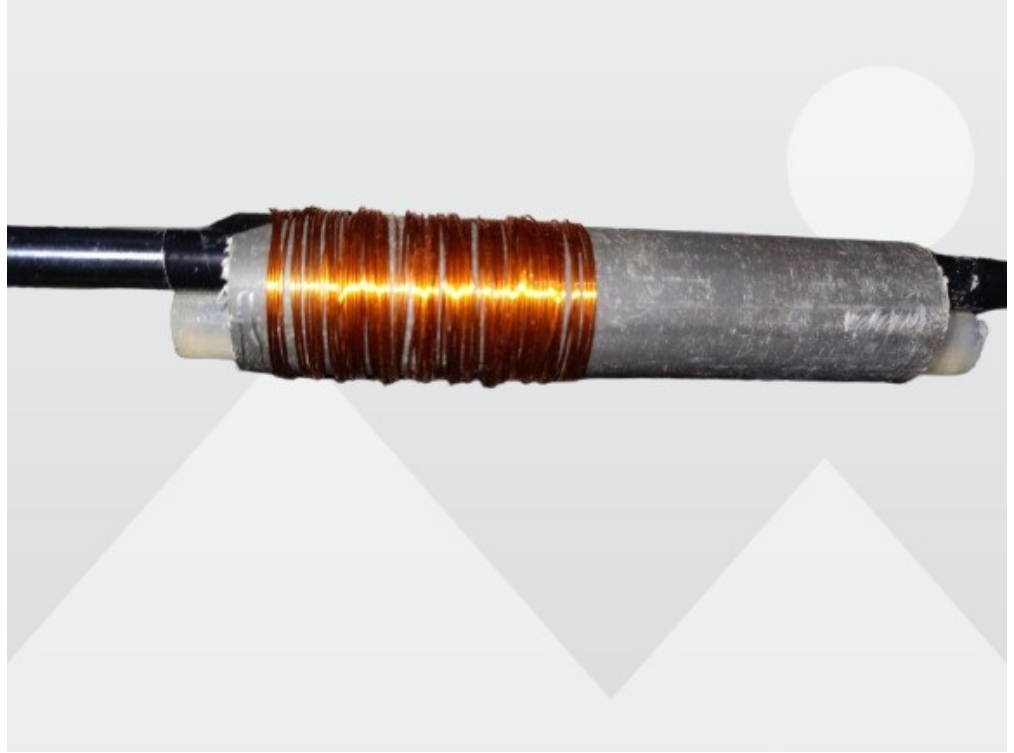

Fig. 7. Cylindrical coil wound by the prototype.

*Operation.* The keypad interface made job entry simple, and the computed turns per layer and traverse steps per layer gave a predictable and repeatable basis for every programmed job.

*Speed limit.* Reducing the spindle pulse interval below 500 µs caused step loss under load. The pulse rate of the Arduino and the torque of the NEMA 17 motors therefore bound the production speed, so the present machine is best suited to small-batch production and training rather than high-volume output.

These results are based on visual and mechanical inspection; inductance, resistance or pitch measurements of the wound coils and a quantitative comparison with manual winding are left for future work.

### *C. Error Sources*

Table III lists the error sources found during testing and their mitigation.

TABLE III
Error Sources and Mitigation

| Error | Cause / symptom | Mitigation |
| --- | --- | --- |
| Traverse drift | Wrong steps-per-mm constant or lead-screw backlash | Re-measure travel for a known number of steps and update the constant; software backlash compensation |
| Motor stalling | Pulse rate too high or insufficient driver current | Increase pulse delay; adjust A4988 current limit; check PSU voltage and current rating |
| Wire breakage | Excessive passive tension or sharp guide edges | Smooth the wire path; tune the tensioner for the wire gauge before the job |
| Invalid input | Zero, negative or out-of-range parameters | Input validation loop rejects the value and prompts again |

## VII. Discussion

### *A. Advantages*

*Cost and accessibility:* the Arduino and CNC Shield platform keeps the hardware cost low, making precision winding feasible for academic projects and small workshops. *Repeatability:* once a job is programmed and the machine calibrated, every coil wound with the same parameters is identical. *Simple interface:* the keypad and LCD allow fast job changeover with fewer setup errors.

### *B. Limitations*

*Open-loop control:* there is no position feedback, so a step lost to mechanical resistance or insufficient current goes undetected and causes cumulative error. *Passive tension:* passive devices struggle to hold constant tension as speed and bobbin diameter vary, which can cause wire trembling or uneven layers [1]. *Geometry:* the two-axis architecture is limited to cylindrical and rectangular coils and cannot produce meander structures that need more axes [4].

### *C. Cost Analysis*

Table IV gives the estimated hardware cost. The total of approximately 9,790 BDT is, by the authors’ estimate, less than 5% of the price of an industrial production-grade winding machine.

TABLE IV
Estimated Hardware Cost

| Component | Function | Cost (BDT) |
| --- | --- | ---: |
| Arduino Mega 2560 | Controller | 1,790 |
| NEMA 17 stepper motors (×2) | X- and Y-axis actuation | 3,000 |
| CNC Shield + drivers | Motor interface | 500 |
| I2C LCD and keypad | User interface | 400 |
| Mechanical hardware (frame, lead screw, etc.) | Structure and motion | 3,700 |
| Power supply unit | Motor power | 400 |
| Total | | 9,790 |

## VIII. Conclusion and Future Work

A low-cost two-axis automatic winding machine for motor and transformer coils was designed, built and tested. An Arduino Mega with a CNC Shield drives two NEMA 17 stepper motors, and a Bresenham-type accumulator keeps the traverse synchronized with the spindle. The final turn count consistently matched the programmed value, the wire lay was uniform at the programmed TPC, and the hardware cost about 9,790 BDT. The machine is a reliable, repeatable and easy-to-operate prototype for small-batch winding of cylindrical and rectangular coils and for teaching motion control.

Future work will address the main limitations: (i) rotary encoders on both axes for closed-loop control that detects and recovers from step loss; (ii) active tension control with a magnetic brake or hysteresis clutch and a dancer arm with a position sensor; (iii) a 32-bit controller such as an ESP32 or STM32, NEMA 23 motors and a 24 V or 48 V supply for higher speed; and (iv) a TFT touch-screen interface that displays the winding profile and stores multiple jobs. Quantitative measurement of pitch error, coil inductance and winding time against manual winding will also be carried out.